\pdfoutput=1
\documentclass[conference]{IEEEtran}
\usepackage{times}
\usepackage[numbers]{natbib}
\usepackage{graphicx}
\usepackage{amsmath,amssymb,booktabs,multirow}
\usepackage[table]{xcolor}
\usepackage{capt-of}
\definecolor{unseentint}{HTML}{EBF4FF}
\definecolor{linknavy}{HTML}{1E40AF}
\usepackage[pdfencoding=auto,colorlinks=true,linkcolor=linknavy,citecolor=linknavy,urlcolor=linknavy,
  pdftitle={Kin-π: Physics-Normalized Policies for Zero-Shot Humanoid Control},
  pdfauthor={Mohamed Adjel}]{hyperref}

\newcommand{\VThreeGOneNfPct}{100.0}
\newcommand{\VThreeGOnePosPct}{100.0}
\newcommand{\VThreeGOneErr}{5.16}

\newcommand{\VThreeHumNf}{99.1}
\newcommand{\VThreeHumPos}{92.6}

\newcommand{\VThreeHumErr}{8.02}

\newcommand{\VThreeTrainSixNf}{97.9}
\newcommand{\VThreeTrainSixPos}{88.9}

\newcommand{\VThreeTrainSixErr}{7.94}

\newcommand{\VThreeSameFamNf}{97.9}
\newcommand{\VThreeSameFamPos}{87.5}

\newcommand{\VThreeSameFamErr}{10.72}

\newcommand{\VThreeUnseenEightNf}{89.6}
\newcommand{\VThreeUnseenEightPos}{73.4}

\newcommand{\VThreeUnseenEightErr}{11.50}

\newcommand{\VThreeBerkeleyNf}{21}
\newcommand{\VThreeBerkeleyPos}{15}

\newcommand{\VThreeAtlasPos}{17}
\newcommand{\VThreeAtlasErr}{16.51}

\newcommand{\VThreeSkeletonPos}{21}

\newcommand{\GrfFixUnseenEightNf}{85.4}
\newcommand{\GrfFixUnseenEightPos}{69.8}

\newcommand{\GrfFixUnseenEightErr}{14.50}

\newcommand{\AbSiRawGOneNfPct}{100.0}
\newcommand{\AbSiRawGOnePosPct}{95.8}
\newcommand{\AbSiRawGOneErr}{5.43}

\newcommand{\AbSiRawHumNf}{99.1}
\newcommand{\AbSiRawHumPos}{90.3}

\newcommand{\AbSiRawHumErr}{8.27}

\newcommand{\AbSiRawTrainSixNf}{99.3}
\newcommand{\AbSiRawTrainSixPos}{89.6}

\newcommand{\AbSiRawTrainSixErr}{8.48}

\newcommand{\AbSiRawSameFamNf}{94.8}
\newcommand{\AbSiRawSameFamPos}{81.2}

\newcommand{\AbSiRawSameFamErr}{12.78}

\newcommand{\AbSiRawUnseenEightNf}{85.9}
\newcommand{\AbSiRawUnseenEightPos}{70.3}

\newcommand{\AbSiRawUnseenEightErr}{13.58}

\newcommand{\AbSiRawBerkeleyPos}{8}

\newcommand{\AbSiRawAtlasErr}{21.08}

\newcommand{\AbNoTreeGOneNfPct}{100.0}
\newcommand{\AbNoTreeGOnePosPct}{95.8}
\newcommand{\AbNoTreeGOneErr}{5.14}

\newcommand{\AbNoTreeHumNf}{98.6}
\newcommand{\AbNoTreeHumPos}{91.7}

\newcommand{\AbNoTreeHumErr}{7.43}

\newcommand{\AbNoTreeTrainSixNf}{97.9}
\newcommand{\AbNoTreeTrainSixPos}{89.6}

\newcommand{\AbNoTreeTrainSixErr}{7.41}

\newcommand{\AbNoTreeSameFamNf}{97.9}
\newcommand{\AbNoTreeSameFamPos}{82.3}

\newcommand{\AbNoTreeSameFamErr}{14.39}

\newcommand{\AbNoTreeUnseenEightNf}{79.2}
\newcommand{\AbNoTreeUnseenEightPos}{64.1}

\newcommand{\AbNoTreeUnseenEightErr}{14.83}

\newcommand{\AbNoTreeBerkeleyNf}{6}
\newcommand{\AbNoTreeBerkeleyPos}{2}

\newcommand{\AbNoZGOneNfPct}{100.0}
\newcommand{\AbNoZGOnePosPct}{83.3}
\newcommand{\AbNoZGOneErr}{5.81}

\newcommand{\AbNoZHumNf}{99.1}
\newcommand{\AbNoZHumPos}{85.2}

\newcommand{\AbNoZHumErr}{10.72}

\newcommand{\AbNoZTrainSixNf}{99.3}
\newcommand{\AbNoZTrainSixPos}{84.0}

\newcommand{\AbNoZTrainSixErr}{8.46}

\newcommand{\AbNoZSameFamNf}{99.0}
\newcommand{\AbNoZSameFamPos}{78.1}

\newcommand{\AbNoZSameFamErr}{14.16}

\newcommand{\AbNoZUnseenEightNf}{67.2}
\newcommand{\AbNoZUnseenEightPos}{51.0}

\newcommand{\AbNoZUnseenEightErr}{16.04}

\newcommand{\HumOnlyGOneNfPct}{95.8}
\newcommand{\HumOnlyGOnePosPct}{83.3}
\newcommand{\HumOnlyGOneErr}{9.23}

\newcommand{\HumOnlyHumNf}{98.6}
\newcommand{\HumOnlyHumPos}{89.4}

\newcommand{\HumOnlyHumErr}{7.97}

\newcommand{\HumOnlyTrainSixNf}{25.0}
\newcommand{\HumOnlyTrainSixPos}{20.8}

\newcommand{\HumOnlyTrainSixErr}{24.77}

\newcommand{\HumOnlySameFamNf}{74.0}
\newcommand{\HumOnlySameFamPos}{59.4}

\newcommand{\HumOnlySameFamErr}{23.25}

\newcommand{\HumOnlyUnseenEightNf}{51.0}
\newcommand{\HumOnlyUnseenEightPos}{37.0}

\newcommand{\HumOnlyUnseenEightErr}{22.07}

\newcommand{\GOneSpecGOneNfPct}{95.8}
\newcommand{\GOneSpecGOnePosPct}{91.7}
\newcommand{\GOneSpecGOneErr}{4.98}

\newcommand{\GOneSpecHumNf}{3.2}
\newcommand{\GOneSpecHumPos}{0.0}

\newcommand{\GOneSpecHumErr}{25.44}

\newcommand{\GOneSpecTrainSixNf}{19.4}
\newcommand{\GOneSpecTrainSixPos}{17.4}

\newcommand{\GOneSpecTrainSixErr}{27.66}

\newcommand{\GOneSpecSameFamNf}{60.4}
\newcommand{\GOneSpecSameFamPos}{54.2}

\newcommand{\GOneSpecSameFamErr}{13.31}

\newcommand{\GOneSpecUnseenEightNf}{16.7}
\newcommand{\GOneSpecUnseenEightPos}{9.9}

\newcommand{\GOneSpecUnseenEightErr}{22.67}

\newcommand{\ZeroActGOneNfPct}{0.0}
\newcommand{\ZeroActGOnePosPct}{0.0}
\newcommand{\ZeroActGOneErr}{20.03}

\newcommand{\ZeroActHumNf}{0.0}
\newcommand{\ZeroActHumPos}{0.0}

\newcommand{\ZeroActHumErr}{24.13}

\newcommand{\ZeroActTrainSixNf}{0.0}
\newcommand{\ZeroActTrainSixPos}{0.0}

\newcommand{\ZeroActTrainSixErr}{23.06}

\newcommand{\ZeroActSameFamNf}{0.0}
\newcommand{\ZeroActSameFamPos}{0.0}

\newcommand{\ZeroActSameFamErr}{20.45}

\newcommand{\ZeroActUnseenEightNf}{0.0}
\newcommand{\ZeroActUnseenEightPos}{0.0}

\newcommand{\ZeroActUnseenEightErr}{21.83}

\newcommand{\AbSiRawDropVThreeUnseenEightNf}{3.7}
\newcommand{\AbSiRawDropVThreeUnseenEightPos}{3.1}

\newcommand{\AbNoTreeDropVThreeUnseenEightNf}{10.4}
\newcommand{\AbNoTreeDropVThreeUnseenEightPos}{9.3}

\newcommand{\AbNoZVsVThreeUnseenEightNf}{-22.4}
\newcommand{\AbNoZVsVThreeUnseenEightPos}{-22.4}

\newcommand{\VThreeRerootOnNf}{83.3}
\newcommand{\VThreeRerootOnPos}{70.8}
\newcommand{\VThreeRerootOnErr}{9.54}
\newcommand{\VThreeRerootOffNf}{66.7}
\newcommand{\VThreeRerootOffPos}{62.5}
\newcommand{\VThreeRerootOffErr}{14.42}
\newcommand{\VThreeBenchGOneNf}{4}

\newcommand{\GOneSpecBenchGOneNf}{3}

\newcommand{\VThreeBenchHumErr}{9.62}
\newcommand{\HumOnlyBenchHumErr}{13.96}

\newcommand{\VThreeHundredUnseenEightNf}{90.6}
\newcommand{\VThreeHundredUnseenEightPos}{75.5}
\newcommand{\VThreeHundredUnseenEightErr}{12.46}

\newcommand{\ScaledHundredUnseenEightNf}{93.4}
\newcommand{\ScaledHundredUnseenEightPos}{80.9}
\newcommand{\ScaledHundredUnseenEightErr}{11.67}

\newcommand{\ScaledHundredXOneNf}{27}

\newcommand{\SimFtHundredUnseenEightNf}{94.0}

\newcommand{\SimFtHundredUnseenEightErr}{13.62}

\newcommand{\SimFtHundredXOneNf}{38}

\newcommand{\VThreeSquatUnseenEightPos}{50.8}

\newcommand{\ScaledAgileUnseenEightNf}{91.1}
\newcommand{\ScaledAgileUnseenEightPos}{76.3}

\newcommand{\ScaledSquatUnseenEightPos}{63.3}

\newcommand{\VThreeLongTwentyUnseenFiveNf}{97.5}
\newcommand{\VThreeLongTwentyUnseenFivePos}{77.5}

\newcommand{\ScaledLongThirtyAllNinePos}{97.2}

\newcommand{\ScaledLongTwentyUnseenFiveNf}{87.5}
\newcommand{\ScaledLongTwentyUnseenFivePos}{85.0}

\newcommand{\SimFtLongThirtyAllNineNf}{100.0}

\newcommand{\RobScaledCleanUnseenFiveNf}{91.7}

\newcommand{\RobScaledDelayThirtyThreeUnseenFiveNf}{49.2}

\newcommand{\RobFtCombThirtyThreeAllNineNf}{83.8}

\newcommand{\RobScaledCombThirtyThreeUnseenFiveNf}{39.2}

\newcommand{\RobFtCombThirtyThreeUnseenFiveNf}{71.7}

\newcommand{\RobDeltaCombThirtyThreeUnseenFiveNf}{+32.5}

\newcommand{\RobFtCombBerkeleyNf}{29.2}

\title{Kin-$\pi$: Physics-Normalized Policies for Zero-Shot Humanoid Control}

\author{\IEEEauthorblockN{Mohamed Adjel}
\IEEEauthorblockA{NaturalPad\\
\href{mailto:mohamed.adjel@naturalpad.fr}{\texttt{mohamed.adjel@naturalpad.fr}}}}

\makeatletter
\g@addto@macro\@maketitle{%
  \setcounter{figure}{0}%
  \vspace{-2mm}
  \begin{center}
    \includegraphics[width=\textwidth]{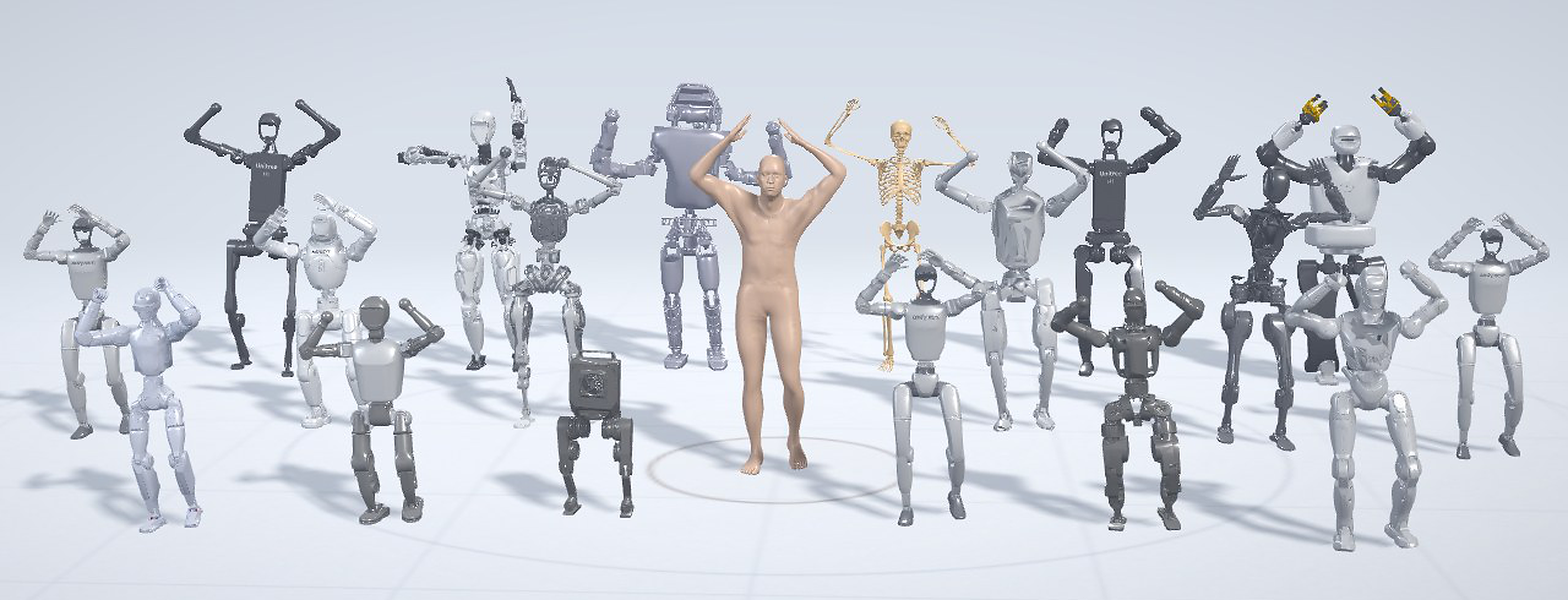}
    \vspace{-5mm}
    \captionof{figure}{\textbf{One physics-normalized policy controlling diverse humanoids and humans zero-shot.} Kin-$\pi$ is a single 3.25M-parameter kinematic-tree Transformer trained on 40 parametric humans and 6 robots in under 6\,h on one RTX~4070. By enforcing automatic pelvis re-rooting, dimensionless Buckingham-$\Pi$ $(M,L,g)$ scaling, exact joint-axis sign symmetry, and kinematic-tree attention with random joint locking, it transfers zero-shot across 28 bodies (16.1--171.7\,kg, 12--52 active joints) without synthetic robot generation or fine-tuning.}
    \label{fig:ymca_hero}
  \end{center}
  \vspace{-3mm}
}
\makeatother

\begin{document}
\maketitle

\begin{figure*}[t]
\centering
\includegraphics[width=\textwidth]{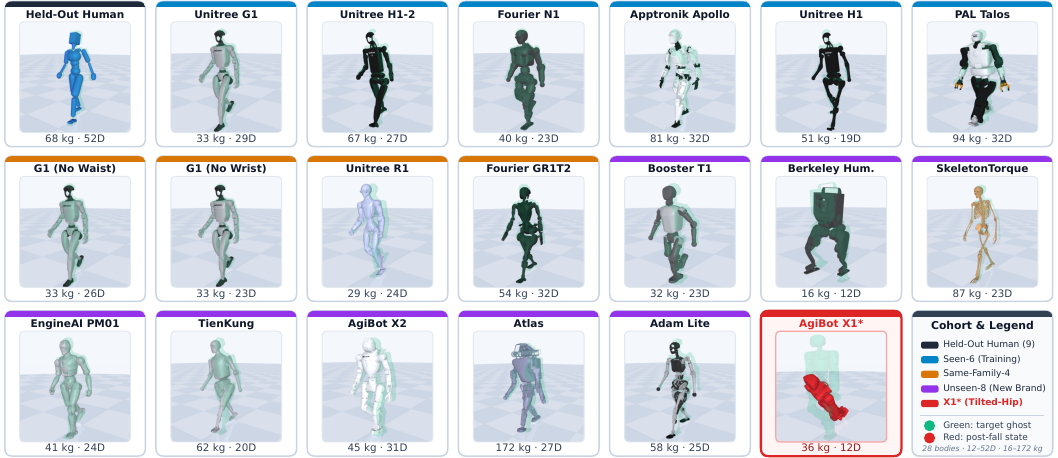}
\vspace{-4mm}
\caption{\textbf{All 19 evaluated humanoids plus a held-out human tracked at 960\,Hz by one shared 3.25M-parameter policy (Kin-$\pi$).} Trained in under 6\,h on one RTX~4070 (40 humans, 6 robots), it transfers zero-shot across 16.1--171.7\,kg and 12--52 joints. Top bars mark test groups: held-out humans (black), Seen-6 training robots (blue), Same-Family-4 variants of training brands (amber), Unseen-8 robots from unseen brands (purple), and tilted-hip AgiBot~X1 (red). Solid bodies track green targets.}
\label{fig:teaser}
\vspace{-3mm}
\end{figure*}

\begin{abstract}
Zero-shot motion tracking across unseen humanoids typically relies on randomly generating thousands of synthetic robots on multi-GPU clusters. Much of this gap comes from arbitrary robot-file choices: physical units, floating-base placement, and joint-axis signs. Removing these choices by construction lets one 3.25M-parameter Transformer trained on 40 parametric humans and 6 robots (under 6 hours on one RTX~4070) transfer zero-shot to new humanoids without finetuning. Our policy, Kin-$\pi$, combines four physics normalizations: automatic pelvis re-rooting, dimensionless Buckingham-$\Pi$ scaling, exact joint-axis sign symmetry, and kinematic-tree attention with random joint locking. We validate zero-shot transfer in MuJoCo on 28 bodies (12--52 active joints): 6 training robots, 9 held-out humans, 4 unseen same-family variants, and 9 unseen-manufacturer robots (16.1--171.7\,kg). On the eight standard unseen-manufacturer robots (Unseen-8), Kin-$\pi$ achieves \VThreeUnseenEightNf\% no-fall completion and \VThreeUnseenEightPos\% strict pose tracking on our 24-clip suite, while completing 100\% of clips on Unitree~G1. Scaling training to 1,168 clean clips lifts 100-clip performance on those eight unseen robots to \ScaledHundredUnseenEightNf\% no-fall and \ScaledHundredUnseenEightPos\% strict tracking, completing all 30\,s walking trials. Two hours of noise-and-delay fine-tuning further raises unseen-robot completion under 33.3\,ms command delay with noise and pushes by \RobDeltaCombThirtyThreeUnseenFiveNf\ percentage points, at a modest clean-tracking cost. Controlled ablations show each normalization prevents a distinct failure mode.
\end{abstract}

\section{Introduction}

Whole-body motion tracking enables agile humanoid control~\cite{liao2025beyondmimic,luo2026sonic,liao2026supermimic}, yet controllers remain tied to one robot's masses, joint order, and motor gains. Recent cross-embodiment work scales training diversity by generating thousands of synthetic robots on GPU clusters~\cite{bohlinger2025extreme,li2026mimicall,xue2026xhugwbc,oh2026polymorph}, treating coordinate conventions and physical symmetries as patterns to rediscover statistically.

Public humanoid models differ in four routine ways that disrupt neural policies despite similar bipedal physics. Masses span over an order of magnitude, from 16.1\,kg (Berkeley Humanoid) to 171.7\,kg (Atlas), shifting inertias and proportional-derivative (PD) motor gains across orders of magnitude in metric units. URDF/MJCF files also pick arbitrary positive hinge signs, flipping angles and torques without altering motion. Excluding dexterous fingers, active body joint counts range from 12 degrees of freedom (DoFs) on leg-only bipeds such as Berkeley Humanoid to 32 DoFs on full-body humanoids such as PAL~Talos (and 52 DoFs on our human models). Some models place the floating base at the upper torso instead of the pelvis (e.g., Booster~T1), distorting root tracking and downstream masses.

We introduce Kin-$\pi$, a 3.25M-parameter kinematic-tree Transformer for zero-shot cross-embodiment control via exact physical normalization, trained on 40 parametric humans and 6 robots in under 6 hours on one NVIDIA~GeForce~RTX~4070 (12\,GiB) with auxiliary dynamics models and critics discarded after training. We validate zero-shot cross-embodiment transfer across 22 unseen bodies (9 held-out humans, 4 unseen same-family variants, and 9 unseen-manufacturer robots) plus the 6 training robots, testing four hypotheses:
\begin{itemize}
\item \textbf{H1 (Scale invariance):} Buckingham-$\Pi$ $(M,L,g)$ scaling prevents collapse on the lightest and heaviest robots (Berkeley, Atlas).
\item \textbf{H2 (Tree attention and joint locking):} Tree biases and random upper-body locking preserve control on fewer-DoF robots, whereas standard attention overfits training joint counts.
\item \textbf{H3 (Joint-axis sign symmetry):} Exact sign-flip symmetry prevents collapse on reversed-axis robots without sign augmentation.
\item \textbf{H4 (Consistent pelvis root):} Automatic pelvis re-rooting removes errors on torso-rooted models without retraining.
\end{itemize}
We also test whether a Unitree~G1 specialist beats multi-robot co-training on Unitree~G1, scale training to 1,168 clean clips, and measure robustness to sensor noise, action delays, and pushes ahead of onboard hardware deployment.

\section{Related Work}

Early morphology-agnostic policies used message passing or attention on simple walkers~\cite{huang2020smp,gupta2022metamorph,sferrazza2024bodytransformer}, while URMA and URMAv2 scaled locomotion via unified decoders and heavy morphology randomization~\cite{bohlinger2025urma,bohlinger2025extreme}. For full-body humanoids, XHugWBC~\cite{xue2026xhugwbc}, X-WBC~\cite{zhang2026xwbc}, Any2Any~\cite{yang2026any2any}, PolyMorph~\cite{oh2026polymorph}, EAGLE~\cite{peng2026eagle}, and VENOM~\cite{padmanabhan2026venom} track retargeted motions~\cite{araujo2025gmr,yang2025omniretarget} via cluster pretraining or robot priors, and MimicAll~\cite{li2026mimicall}, MorphMimic~\cite{yang2026morphmimic}, and ImpedanceMimic~\cite{jammot2026impedancemimic} reach hardware via randomization or learned impedance. We adopt SuperMimic's differentiable world-model training~\cite{liao2026supermimic} so each multi-robot run finishes in under 6 hours on one GPU, and ask how far exact physics normalization carries a compact policy trained on 6 robots.

Two concurrent works relate closely to ours. GaugeBench~\cite{malladi2026gaugebench} showed that flipped joint axes break morphology-aware policies and mitigated this via sign-flip augmentation or paired-description transforms; Kin-$\pi$ removes this ambiguity inside every input and output layer with exact sign equivariance and no augmentation. P\'ascoa et al.~\cite{pascoa2025buckingham} applied Buckingham-$\Pi$ scaling to low-DoF benchmarks (pendulum, HalfCheetah); we extend mass--length--gravity scaling to 3D floating-base humanoids across link inertias, gains, and scaled copies, showing how all four normalizations interact during zero-shot transfer.

\section{Method: The Four Normalizations of Kin-$\pi$}

\begin{figure*}[t]
\centering
\includegraphics[width=\textwidth]{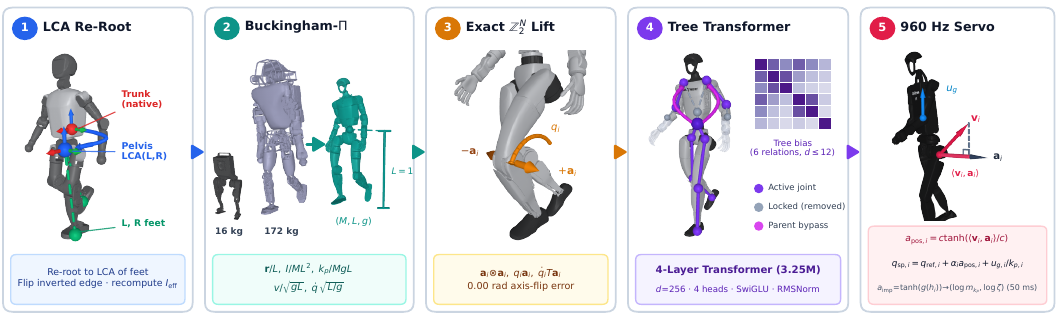}
\vspace{-4mm}
\caption{\textbf{The five-stage Kin-$\pi$ pipeline.} Any floating-base humanoid passes through (1) automatic least-common-ancestor (LCA) pelvis re-rooting, (2) Buckingham-$\Pi$ $(M,L,g)$ scaling, and (3) exact sign-invariant encoding ($\mathbb{Z}_2^N$). A shared 3.25M-parameter Transformer (4) adds tree attention biases over active joints (bypassing randomly locked joints during training so 10--52 stay active) before projecting predicted 3D vectors onto joint axes $\mathbf{a}_i$ for a 960\,Hz variable-impedance controller (5). Per-topology world models and critics exist only during training.}
\label{fig:arch}
\vspace{-3mm}
\end{figure*}

Given any floating-base MuJoCo humanoid~\cite{todorov2012mujoco} with $N$ actuated hinge joints ($N \in [12, 32]$ on robots, 52 on humans), total mass $M$, and standing pelvis height $L$, our 30\,Hz policy reads static link properties, current joint and root state, and the next $K{=}10$ reference frames (0.33\,s lookahead). It outputs joint position offsets and stiffness--damping (impedance) targets for a 960\,Hz low-level PD controller (Fig.~\ref{fig:arch}).

\subsection{Automatic Pelvis Re-Rooting}
Booster~T1 and several public URDFs place the floating base at the upper torso instead of the pelvis. When the torso leans or twists, the root drifts from the lower body and downstream link masses point the wrong way.

We fix this automatically at load time without editing XML files. Locating the left and right feet along the leg chains, we identify the pelvis as their least common ancestor and rebuild the kinematic tree outward from it. Joints between the old torso root and the pelvis are reversed, updating their offsets and axis directions in the pelvis frame, and a bottom-up pass from the limbs back to the pelvis recomputes each link's downstream mass $m_b^{\text{sub}}$ and each joint's effective inertia $I_i^{\text{eff}}$.

\subsection{Dimensionless Buckingham-$\Pi$ Scaling and Randomization}
In metric units, a 171.7\,kg Atlas has inertias and motor gains orders of magnitude larger than a 16.1\,kg Berkeley Humanoid, despite identical balance physics. We remove this scale gap by measuring each robot in its own natural units: total mass $M$, standing pelvis height $L$, and gravity $g = 9.81\,\text{m/s}^2$. Because a walking leg behaves like a pendulum of length $L$ swinging under gravity $g$, taller robots naturally swing slower: the characteristic swing period scales as $T = \sqrt{L/g}$, and moving one leg length per period defines a characteristic speed $V = L/T = \sqrt{gL}$. Measuring time in units of $T$ and speed in units of $V$ places short and tall humanoids at the same Froude number ($v^2/gL$), where their balance dynamics match.

\begin{table}[b]
\centering
\caption{Dimensionless Buckingham-$\Pi$ Input Normalization ($M$: mass, $L$: pelvis height, $g$: gravity, $T{=}\sqrt{L/g}$, $V{=}\sqrt{gL}$).}
\label{tab:pi_norm}
\vspace{-1mm}
\footnotesize
\renewcommand{\arraystretch}{1.22}
\begin{tabular*}{\columnwidth}{@{\extracolsep{\fill}}lll@{}}
\toprule
\textbf{Physical Quantity} & \textbf{SI Units} & \textbf{Normalized Policy Input} \\
\midrule
Joint \& CoM offsets $\mathbf{r}_i, \mathbf{c}_i$ & m & $\mathbf{r}_i / L,\;\; \mathbf{c}_i / L$ \\
Linear / angular vel.\ $v, \dot{q}_i$ & m/s, rad/s & $v / V,\;\; \dot{q}_i T$ \\
Downstream mass $m_i^{\text{sub}}$ & kg & $\log(m_i^{\text{sub}} / M)$ \\
Effective inertia $I_i^{\text{eff}}$ & kg$\cdot$m$^2$ & $\log(I_i^{\text{eff}} / ML^2)$ \\
Rotor inertia $J_{\text{arm},i}$ & kg$\cdot$m$^2$ & $\log(1 + 10^3 J_{\text{arm},i} / ML^2)$ \\
PD stiffness $k_{p,0,i}$ & N$\cdot$m/rad & $\log(k_{p,0,i} / MgL)$ \\
Torque limit $\tau_{\max,i}$ & N$\cdot$m & $\log(\tau_{\max,i} / MgL)$ \\
\bottomrule
\end{tabular*}
\vspace{-1mm}
\end{table}

Table~\ref{tab:pi_norm} summarizes how every geometric, kinematic, inertial, and actuator input becomes unit-free. Terms spanning orders of magnitude are log-compressed, and each joint also receives its angle bounds $(q_{\text{lo},i}, q_{\text{hi},i})$ and a leg-joint indicator.

During retargeting, robot motions are time-scaled by $\sqrt{L_{\text{robot}}/L_{\text{human}}}$ so shorter robots step faster at the same Froude number. To widen training diversity, we also add $0.85\times$ and $1.15\times$ geometrically scaled copies of each robot at constant material density, scaling masses, inertias, and motor gains consistently with size while replaying these copies and the 40 humans at the base 30\,Hz rate. Each episode randomizes dimensionless masses, center-of-mass (CoM) offsets, and motor gains, plus joint limits when scaling.

\subsection{Exact Joint-Axis Sign Symmetry ($\mathbb{Z}_2^N$)}
Each hinge joint in a robot file specifies a unit axis $\mathbf{a}_i$ that picks its positive rotation direction. Reversing that arrow ($\mathbf{a}_i \mapsto -\mathbf{a}_i$) leaves the physical robot unchanged, yet flips the sign of joint angle $q_i$, velocity $\dot{q}_i$, and bounds $[q_{\text{lo},i}, q_{\text{hi},i}] \mapsto [-q_{\text{hi},i}, -q_{\text{lo},i}]$, disrupting standard networks. Instead of sign-flip augmentation~\cite{malladi2026gaugebench}, we build exact symmetry under arbitrary per-joint sign flips $\sigma_i \in \{\pm 1\}$ (group $\mathbb{Z}_2^N$) into the architecture.

The idea is simple: multiply each signed scalar by its own unit axis $\mathbf{a}_i$ expressed in the pelvis frame. Since $(-1)\times(-1)=+1$, flipping both leaves their product unchanged:
\begin{equation}
(\sigma_i q_i)(\sigma_i \mathbf{a}_i) = q_i \mathbf{a}_i, \qquad (\sigma_i \dot{q}_i)(\sigma_i \mathbf{a}_i) = \dot{q}_i \mathbf{a}_i.
\label{eq:z2in}
\end{equation}
Every joint input uses this rule. The undirected hinge line is encoded by the symmetric matrix $\mathbf{a}_i \mathbf{a}_i^\top$, and bounds split into sign-free span $q_{\text{hi},i} - q_{\text{lo},i}$ and midpoint vector $q_{\text{mid},i}\mathbf{a}_i$. Current state combines $(q_i\mathbf{a}_i, \dot{q}_i T\mathbf{a}_i)$ with root-relative link positions and velocities, while the $K{=}10$ future reference frames encode $(\Delta q_{i,k}\mathbf{a}_i, \dot{q}_{\text{ref},i,k} T\mathbf{a}_i)$.

Since all inputs stay identical under axis flips, the Transformer outputs the same feature $\mathbf{h}_i \in \mathbb{R}^d$. A linear head predicts a 3D target vector $\mathbf{v}_i = W_{\text{pos}}\mathbf{h}_i \in \mathbb{R}^3$ and projects it onto $\mathbf{a}_i$:
\begin{equation}
a_{\text{pos},i} = c_{\text{act}} \tanh\!\left(\frac{\langle \mathbf{v}_i, \mathbf{a}_i \rangle}{c_{\text{act}}}\right), \quad c_{\text{act}} = 1.5.
\label{eq:z2out}
\end{equation}
Stiffness and damping read only $\mathbf{h}_i$ and stay unchanged, while reversing any joint axes flips $a_{\text{pos},i}$ with the exact opposite sign and identical magnitude (0.00\,rad discrepancy between original and axis-flipped robot files), guaranteeing identical physical motion to machine precision without sign-flip augmentation.

\subsection{Kinematic-Tree Attention and Random Joint Locking}
Standard self-attention treats joints as an unordered list, so policies overfit the joint count seen in training. Following Graphormer~\cite{ying2021graphormer}, each head adds a learned bias based on how many links separate joints $u$ and $v$ along the skeleton (up to 12 hops) and six pelvis-rooted relations: \emph{self}, \emph{root-joint}, \emph{ancestor}, \emph{descendant}, \emph{same-branch}, and \emph{cross-branch}.

To prepare for robots with fewer upper-body joints, we randomly lock subsets of waist, arm, wrist, or human spine and neck joints in 50\% of human episodes and 35\% of multi-DoF robot episodes, leaving between 10 and 52 active joints. Locked joints are held stiff and removed from the Transformer input, their mass and inertia merge into the nearest active parent, and remaining children link directly to that parent (the parent-bypass links in Fig.~\ref{fig:arch}, stage 4) before tree distances are recomputed.

\subsection{Variable-Impedance Control and Single-GPU Training}
Building on variable-impedance tracking~\cite{jammot2026impedancemimic}, the 960\,Hz controller tracks joint targets $q_{\text{sp},i}$ centered on reference angle $q_{\text{ref},i}$:
\begin{equation}
q_{\text{sp},i} = q_{\text{ref},i} + \alpha_i a_{\text{pos},i} + \frac{u_{g,i}}{k_{p,i}},
\end{equation}
where $\alpha_i = \min(\tau_{\max,i}/k_{p,0,i}, \text{cap}_i)$ bounds offsets by each motor's torque limit and safe angle cap. Analytic gravity compensation $u_{g,i}$ supports non-load-bearing upper limbs (arms, wrists, neck, and head) and stays zero on legs and spine. A second head predicts per-joint stiffness multipliers $m_{k_p,i} \in [0.4, 2.5]$ and damping ratios $\zeta_i \in [0.3, 1.8]$ through a 50\,ms low-pass filter to set $k_{p,i} = k_{p,0,i} m_{k_p,i}$ and $k_{d,i} = 2\zeta_i\sqrt{k_{p,i} I_{\text{eff},i}}$.

To avoid differentiating 960\,Hz contact directly, we train with SuperMimic's model-based actor--critic method~\cite{liao2026supermimic} over 32-step imagined rollouts. Per-topology multi-layer perceptron (MLP) world models supply analytic gradients to the shared 4-layer Kin-$\pi$ Transformer (256 hidden units, 4 heads, 3.25M parameters), while auxiliary critics estimate future reward beyond step 32; both are discarded after training. Each full run trains for 4,500 iterations in 5.5--6.2 hours on one RTX~4070 GPU, using under 7\,GiB of GPU memory.

\begin{table}[b]
\centering
\caption{Evaluation Cohorts (28 Disjoint Bodies Shown in Fig.~\ref{fig:teaser}).}
\label{tab:cohorts}
\vspace{-1.5mm}
\setlength{\tabcolsep}{4.2pt}
\scriptsize
\begin{tabular}{@{}lcccc@{}}
\toprule
\textbf{Test Group} & \textbf{Count} & \textbf{Mass (kg)} & \textbf{Height $L$ (m)} & \textbf{DoFs} \\
\midrule
Held-Out Humans & 9 & 25.3--123.3 & 0.70--1.18 & 52 \\
Seen-6 (training robots) & 6 & 33.3--94.0 & 0.70--1.08 & 19--32 \\
Same-Family-4 (seen brands) & 4 & 28.9--54.0 & 0.74--0.95 & 23--32 \\
Unseen-8 (new brands) & 8 & 16.1--171.7 & 0.56--0.99 & 12--31 \\
AgiBot~X1 (tilted-hip limit) & 1 & 36.1 & 0.63 & 12 \\
\bottomrule
\end{tabular}
\vspace{-2.5mm}
\end{table}

\begin{table*}[t]
\centering
\caption{Zero-Shot Generalization and Controlled Ablations on the 24-Clip Held-Out Suite (\emph{no-fall\% / strict\% / mean err (cm)}). Primary zero-shot results (\textbf{Unseen-8}) are highlighted first; best value per metric is in \textbf{bold}. Unitree~G1 is shown separately from Seen-6 to compare with G1-Specialist.}
\label{tab:master}
\vspace{-1.5mm}
\setlength{\tabcolsep}{6.0pt}
\setlength{\aboverulesep}{0pt}
\setlength{\belowrulesep}{0pt}
\renewcommand{\arraystretch}{1.12}
\footnotesize
\begin{tabular}{@{}l>{\columncolor{unseentint}}ccccc@{}}
\toprule
\textbf{Model / Ablation (230 clips, 4.5k iters, one RTX 4070)} & \textbf{Unseen-8} & \textbf{Humans (9)} & \textbf{Seen-6} & \textbf{Same-Family-4} & \textbf{Unitree G1} \\
\midrule
\textbf{Kin-$\pi$} & \textbf{\VThreeUnseenEightNf}/\textbf{\VThreeUnseenEightPos}/\textbf{\VThreeUnseenEightErr} & \textbf{\VThreeHumNf}/\textbf{\VThreeHumPos}/\VThreeHumErr & \VThreeTrainSixNf/\VThreeTrainSixPos/\VThreeTrainSixErr & \VThreeSameFamNf/\textbf{\VThreeSameFamPos}/\textbf{\VThreeSameFamErr} & \textbf{\VThreeGOneNfPct}/\textbf{\VThreeGOnePosPct}/\VThreeGOneErr \\
\midrule
Without Buckingham-$\Pi$ (raw metric) & \AbSiRawUnseenEightNf/\AbSiRawUnseenEightPos/\AbSiRawUnseenEightErr & \textbf{\AbSiRawHumNf}/\AbSiRawHumPos/\AbSiRawHumErr & \textbf{\AbSiRawTrainSixNf}/\textbf{\AbSiRawTrainSixPos}/\AbSiRawTrainSixErr & \AbSiRawSameFamNf/\AbSiRawSameFamPos/\AbSiRawSameFamErr & \textbf{\AbSiRawGOneNfPct}/\AbSiRawGOnePosPct/\AbSiRawGOneErr \\
Without tree bias \& joint locking & \AbNoTreeUnseenEightNf/\AbNoTreeUnseenEightPos/\AbNoTreeUnseenEightErr & \AbNoTreeHumNf/\AbNoTreeHumPos/\textbf{\AbNoTreeHumErr} & \AbNoTreeTrainSixNf/\textbf{\AbNoTreeTrainSixPos}/\textbf{\AbNoTreeTrainSixErr} & \AbNoTreeSameFamNf/\AbNoTreeSameFamPos/\AbNoTreeSameFamErr & \textbf{\AbNoTreeGOneNfPct}/\AbNoTreeGOnePosPct/\AbNoTreeGOneErr \\
Without $\mathbb{Z}_2^N$ sign symmetry & \AbNoZUnseenEightNf/\AbNoZUnseenEightPos/\AbNoZUnseenEightErr & \textbf{\AbNoZHumNf}/\AbNoZHumPos/\AbNoZHumErr & \textbf{\AbNoZTrainSixNf}/\AbNoZTrainSixPos/\AbNoZTrainSixErr & \textbf{\AbNoZSameFamNf}/\AbNoZSameFamPos/\AbNoZSameFamErr & \textbf{\AbNoZGOneNfPct}/\AbNoZGOnePosPct/\AbNoZGOneErr \\
\midrule
Human-Only (0 robots) & \HumOnlyUnseenEightNf/\HumOnlyUnseenEightPos/\HumOnlyUnseenEightErr & \HumOnlyHumNf/\HumOnlyHumPos/\HumOnlyHumErr & \HumOnlyTrainSixNf/\HumOnlyTrainSixPos/\HumOnlyTrainSixErr & \HumOnlySameFamNf/\HumOnlySameFamPos/\HumOnlySameFamErr & \HumOnlyGOneNfPct/\HumOnlyGOnePosPct/\HumOnlyGOneErr \\
G1-Specialist (Unitree G1 only) & \GOneSpecUnseenEightNf/\GOneSpecUnseenEightPos/\GOneSpecUnseenEightErr & \GOneSpecHumNf/\GOneSpecHumPos/\GOneSpecHumErr & \GOneSpecTrainSixNf/\GOneSpecTrainSixPos/\GOneSpecTrainSixErr & \GOneSpecSameFamNf/\GOneSpecSameFamPos/\GOneSpecSameFamErr & \GOneSpecGOneNfPct/\GOneSpecGOnePosPct/\textbf{\GOneSpecGOneErr} \\
Zero-Action PD (open-loop) & \ZeroActUnseenEightNf/\ZeroActUnseenEightPos/\ZeroActUnseenEightErr & \ZeroActHumNf/\ZeroActHumPos/\ZeroActHumErr & \ZeroActTrainSixNf/\ZeroActTrainSixPos/\ZeroActTrainSixErr & \ZeroActSameFamNf/\ZeroActSameFamPos/\ZeroActSameFamErr & \ZeroActGOneNfPct/\ZeroActGOnePosPct/\ZeroActGOneErr \\
\bottomrule
\end{tabular}
\vspace{-3mm}
\end{table*}

\section{Experimental Validation and Controlled Ablations}

\subsection{Datasets, Test Splits, and Evaluation Protocol}
Training uses 40 parametric humans on 240 clips and six training robots, called Seen-6, on 226 clips each, drawn from CMU~\cite{cmu_mocap}, AddBiomechanics~\cite{werling2024addbiomechanics}, Harmony4D~\cite{khirodkar2024harmony4d}, and captured walks with zero test overlap. We evaluate 28 disjoint bodies across five groups (Fig.~\ref{fig:teaser}, Table~\ref{tab:cohorts}): 9 held-out humans, Seen-6 (the 6 training robots), Same-Family-4 (4 unseen variants from training brands), Unseen-8 (8 standard robots from unseen brands), and tilted-hip AgiBot~X1.

We evaluate across five test suites: a 24-clip core suite, a 100-clip suite containing 38 agile motions, 4 dynamic stress clips, 12 continuous 20--30\,s trials, and 14 noise, delay, and push tests on nine representative bodies including five Unseen-8 robots. No-Fall requires pelvis height error $\le 0.40L$ without tipping over, while Strict Pos additionally requires worst-frame mean body position error $\max_t \text{err}_m(t) \le 0.50L$.

All robots share uniform 960\,Hz MuJoCo physics with 10\,Hz critically damped PD actuators, and open-loop playback (Zero-Action PD) fails every clip on all 28 bodies. In Table~\ref{tab:master}, Kin-$\pi$ denotes our complete policy combining all four physics normalizations, trained on 40 humans and six robots (230 clips per robot); each ablation removes one normalization under identical training settings.

\begin{figure*}[t]
\centering
\includegraphics[width=\textwidth]{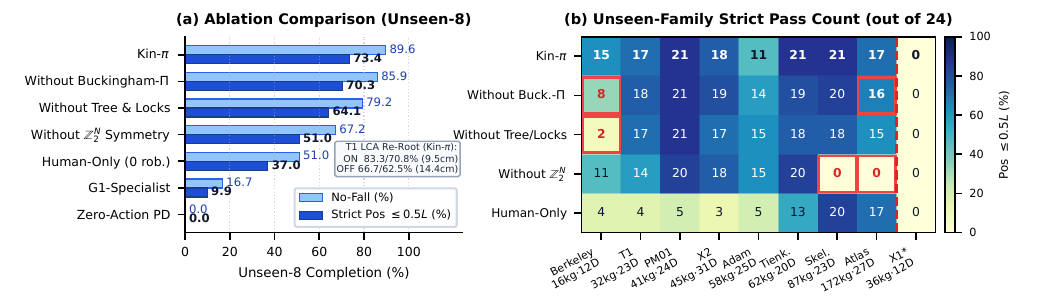}
\vspace{-4mm}
\caption{\textbf{Ablation results across unseen humanoid robots.} \emph{(a)} Removing any normalization lowers Kin-$\pi$ completion on Unseen-8, while Zero-Action PD scores 0.0\% on all 28 bodies (inset: Booster~T1 re-rooting). \emph{(b)} Per-robot strict passes out of 24 across Unseen-8 and X1 isolate each failure mode (red boxes): lightest and heaviest robots without Buckingham-$\Pi$, 12-DoF Berkeley without tree bias and locking, reversed-axis SkeletonTorque and Atlas without $\mathbb{Z}_2^N$, and commercial humanoids without robot co-training.}
\label{fig:ablations}
\vspace{-3mm}
\end{figure*}

\subsection{Ablation Results for H1--H4 and Co-Training}
Table~\ref{tab:master} and Fig.~\ref{fig:ablations} test H1--H4 on the 24-clip suite. Kin-$\pi$ sweeps all three metrics on Unseen-8 (\VThreeUnseenEightNf\% no-fall, \VThreeUnseenEightPos\% strict, \VThreeUnseenEightErr\,cm error), and removing any normalization breaks the exact regime it was built to handle:
\begin{itemize}
\item \textbf{H1 (Buckingham-$\Pi$):} Replacing dimensionless inputs with standardized metric units lowers Unseen-8 no-fall by \AbSiRawDropVThreeUnseenEightNf\,percentage points (pp) and strict tracking by \AbSiRawDropVThreeUnseenEightPos\,pp. Both mass extremes suffer most: 16.1\,kg Berkeley Humanoid drops from \VThreeBerkeleyPos\ to \AbSiRawBerkeleyPos\ strict passes out of 24, while 171.7\,kg Atlas error rises from \VThreeAtlasErr\ to \AbSiRawAtlasErr\,cm.
\item \textbf{H2 (Tree Bias and Joint Locking):} Removing tree biases and joint locking slightly reduces error on training layouts, yet drops Unseen-8 no-fall by \AbNoTreeDropVThreeUnseenEightNf\,pp and strict tracking by \AbNoTreeDropVThreeUnseenEightPos\,pp. On 12-DoF Berkeley Humanoid, no-fall passes collapse from \VThreeBerkeleyNf\ to \AbNoTreeBerkeleyNf\ out of 24 and strict passes drop from \VThreeBerkeleyPos\ to \AbNoTreeBerkeleyPos.
\item \textbf{H3 (Exact $\mathbb{Z}_2^N$ Sign Symmetry):} Dropping sign symmetry causes the largest collapse on Unseen-8 ($\AbNoZVsVThreeUnseenEightNf$\,pp no-fall and $\AbNoZVsVThreeUnseenEightPos$\,pp strict), leaving SkeletonTorque with zero passing clips (down from \VThreeSkeletonPos\ strict passes) and Atlas with one no-fall clip and zero strict passes (down from \VThreeAtlasPos). In a 5\,s standing test, SkeletonTorque falls after 24.7\% of the trial under default axes, yet stands the full 5\,s once all actuated axis signs are reversed.
\item \textbf{H4 (Automatic Pelvis Re-Rooting):} Disabling pelvis re-rooting at test time on torso-rooted Booster~T1 drops Kin-$\pi$ no-fall from \VThreeRerootOnNf\% to \VThreeRerootOffNf\% and strict tracking from \VThreeRerootOnPos\% to \VThreeRerootOffPos\% (Fig.~\ref{fig:ablations}a inset), while raising tracking error from \VThreeRerootOnErr\ to \VThreeRerootOffErr\,cm.
\end{itemize}

Co-training humans and six robots benefits both groups. Training on humans alone (Human-Only) transfers to some unseen robots such as Atlas and SkeletonTorque, yet fails broadly across commercial humanoids (Fig.~\ref{fig:ablations}b, reaching only \HumOnlyUnseenEightNf\% no-fall on Unseen-8) and worsens human error on dynamic stress clips from \VThreeBenchHumErr\ to \HumOnlyBenchHumErr\,cm. Conversely, the Unitree~G1 specialist (G1-Specialist) fails on other morphologies and does not outperform Kin-$\pi$ on Unitree~G1 itself, achieving \GOneSpecGOneNfPct\% vs.\ \VThreeGOneNfPct\% no-fall (\GOneSpecGOnePosPct\% vs.\ \VThreeGOnePosPct\% strict) on the 24-clip suite and \GOneSpecBenchGOneNf\ vs.\ \VThreeBenchGOneNf\ stress clips, although it achieves slightly lower mean error on G1 (\GOneSpecGOneErr\ vs.\ \VThreeGOneErr\,cm).

\subsection{Corpus Scaling, Sim-to-Real Robustness, and Failure Cases}

\begin{figure}[t]
\centering
\includegraphics[width=\columnwidth]{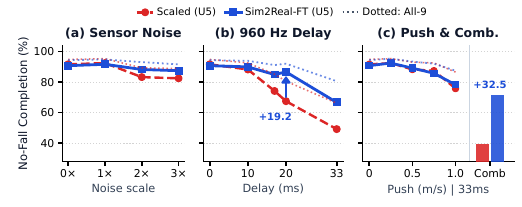}
\vspace{-4mm}
\caption{\textbf{Robustness to noise, command delay, and pushes (Scaled vs.\ 2\,h fine-tuned Sim2Real-FT).} No-fall completion on five unseen-brand robots (U5) and all nine tested bodies (All-9) across sensor noise ($0$--$3\times$), 960\,Hz command delay ($0$--$33.3$\,ms), brief horizontal pushes ($0$--$1.0$\,m/s), and combined stress ($1\times$ noise, 33.3\,ms delay, 0.5\,m/s push).}
\label{fig:robustness}
\vspace{-3mm}
\end{figure}

Scaling Kin-$\pi$ from 230 to 1,168 clean clips over 10.8\,h on one RTX~4070 lifts performance across the 100-clip suite. On Unseen-8, no-fall completion rises from \VThreeHundredUnseenEightNf\% to \ScaledHundredUnseenEightNf\%, strict tracking climbs from \VThreeHundredUnseenEightPos\% to \ScaledHundredUnseenEightPos\%, and mean error drops from \VThreeHundredUnseenEightErr\ to \ScaledHundredUnseenEightErr\,cm. Gains carry over to the 38 agile clips, where Unseen-8 reaches \ScaledAgileUnseenEightNf\% no-fall and \ScaledAgileUnseenEightPos\% strict tracking, with squat and stair strict passes jumping from \VThreeSquatUnseenEightPos\% to \ScaledSquatUnseenEightPos\%. Continuous 30\,s walking also finishes all 36 trials at \ScaledLongThirtyAllNinePos\% strict tracking with minimal drift. Two trade-offs remain: ballistic kicks still miss strict tracking on Unseen-8 (87.5\% no-fall), and 20\,s unedited clips on the five unseen robots dip from \VThreeLongTwentyUnseenFiveNf\% to \ScaledLongTwentyUnseenFiveNf\% no-fall even as strict passes climb from \VThreeLongTwentyUnseenFivePos\% to \ScaledLongTwentyUnseenFivePos\%.

To test sim-to-real sensitivity before hardware deployment, we apply sensor noise, 960\,Hz command-buffer delays up to 33.3\,ms, and brief horizontal pushes across nine bodies, including five unseen-brand robots (Fig.~\ref{fig:robustness}). Unseen robots tolerate noise and moderate pushes well, yet command lag hurts sharply: no-fall completion falls from \RobScaledCleanUnseenFiveNf\% clean to \RobScaledDelayThirtyThreeUnseenFiveNf\% at 33.3\,ms delay and \RobScaledCombThirtyThreeUnseenFiveNf\% under combined noise, delay, and push stress. Two hours of fine-tuning with randomized noise and lag lifts combined-stress completion on those five unseen robots by $\RobDeltaCombThirtyThreeUnseenFiveNf$\,pp to \RobFtCombThirtyThreeUnseenFiveNf\%, and to \RobFtCombThirtyThreeAllNineNf\% across all nine bodies, while preserving \SimFtLongThirtyAllNineNf\% completion on 30\,s walking and \SimFtHundredUnseenEightNf\% no-fall on 100-clip Unseen-8. This robustness trades off clean precision: 100-clip Unseen-8 error rises from \ScaledHundredUnseenEightErr\ to \SimFtHundredUnseenEightErr\,cm, strict passes dip 1--3\,pp on unseen groups, and lightweight 16.1\,kg Berkeley Humanoid stays at \RobFtCombBerkeleyNf\% under combined 33.3\,ms lag.

Two failure cases persist. On AgiBot~X1, whose hip-pitch axes tilt $\pm 45^\circ$ in the pitch--yaw plane below a welded torso, joint-limit randomization lifts 100-clip no-fall from 2--3\% to \ScaledHundredXOneNf--\SimFtHundredXOneNf\%, yet oblique hip coupling remains unsolved. Adding estimated ground-reaction-force supervision during robot training also degrades generalization, lowering Unseen-8 no-fall from \VThreeUnseenEightNf\% to \GrfFixUnseenEightNf\% and strict tracking from \VThreeUnseenEightPos\% to \GrfFixUnseenEightPos\% (raising error from \VThreeUnseenEightErr\ to \GrfFixUnseenEightErr\,cm), because retargeted robot dynamics disagree with human-estimated forces.

\section{Limitations and Future Work}

Our current evaluation runs in MuJoCo using pelvis height and velocity rather than pure onboard inertial measurement unit (IMU) and encoder odometry, alongside 10-step reference lookahead, upper-limb gravity compensation, and uniform 960\,Hz actuators. Scaling and stress testing also highlight four technical limitations. First, delay fine-tuning trades clean tracking precision for lag resilience, and lightweight 16.1\,kg Berkeley Humanoid still fails most trials under combined 33.3\,ms command delay. Second, longer scaling and fine-tuning runs suffer from late critic instability, and highly ballistic motions such as kicks still fail strict pose tracking on unseen robots. Third, simulated 200\,Hz walking impact loading rates remain several times higher than real human force-plate measurements, with high peak joint torques during deep squats. Fourth, tilted-hip kinematics on AgiBot~X1 and weak-torque actuators on Fourier~GR1T2 remain open failure modes, and our controlled ablations are single-seed.

Future work will address each of these limitations directly. Adding short action histories, delay conditioning, and gradual noise-and-delay curricula should close the clean-vs.-lag trade-off and stabilize lightweight bipeds before distilling to pure onboard IMU and joint-encoder observations across MuJoCo, IsaacLab, and real hardware. To improve long-horizon stability and motion quality, we plan to stabilize critic updates with target networks and value clipping, emphasize ballistic motions alongside tilted-axis and low-torque randomization, and penalize excessive ground-impact rates and joint torques. We also plan to run multi-seed evaluations on long-horizon LAFAN1~\cite{harvey2020lafan1} and 100STYLE~\cite{mason2022100style} benchmarks, together with equal-compute single-GPU comparisons against sign-flip augmentation~\cite{malladi2026gaugebench}, per-robot metric normalization, and random morphology generation.

\renewcommand{\bibfont}{\footnotesize}
\bibliographystyle{plainnat}
\bibliography{references}

\end{document}